# Scaling up humour understanding? Frontier LLMs increasingly reproduce professional comedians' structural sensitivity to joke variants

**Ori Amir**
Computational Social Science (MACSS), University of Chicago, USA
oamir@uchicago.edu

**Christian F. Hempelmann**
Semantic AI and Creativity Lab, East Texas A&M University, USA
c.hempelmann@etamu.edu

**Willibald Ruch**
Department of Psychology, University of Zurich, Switzerland

## Abstract

*There is ongoing debate in the literature about the extent to which large language models (LLMs) understand verbal humour. Much prior work has relied on prompting LLMs to explain jokes or generate humorous content, yielding mixed evidence of comprehension versus surface-level pattern matching. We introduce a novel methodology that sidesteps explicit explanation: we assess whether LLMs' implicit similarity judgements between anchor jokes and systematic variants align with human judgements, using the General Theory of Verbal Humour (GTVH) framework (Attardo & Raskin, 1991). Models rated anchor–variant pairs (1–4 scale) across six Knowledge Resources (Language, Narrative Strategy, Target, Situation, Logical Mechanism, Script Opposition) in three joke families. We compared 13 frontier LLMs (from OpenAI, Anthropic, xAI, Google, Qwen) against two published human benchmarks: professional comedians (Cain et al., 2024) and non-expert controls (Ruch et al., 1993). State-of-the-art models achieved high alignment with comedians (Spearman $\rho = 0.94–0.97$), substantially outperforming earlier generations ($\rho \approx 0.76$). Generational analysis revealed strong improvement in comedian alignment ($\beta = 0.09$, $p < 0.001$), with early models recapitulating the shallower similarity judgement pattern of controls. Given the particular snapshot of models available in early 2026, the generational effect is only present when alignment is measured against comedians rather than controls. These findings suggest that the newer models' design, training, or scale increasingly captures the model of hierarchical structure of verbal humour as understood by expert humans.*

# 1. Introduction

The debate over whether large language models (LLMs) can truly understand humour in a human-like way remains unresolved. Some claims suggested that models as early as Google’s PaLM 540B (evaluated 2022) and OpenAI’s GPT-4 already approached or even surpassed human-level humour comprehension in certain tasks (e.g., Chowdhery et al., 2023; Hessel et al., 2023), while others argue that LLMs merely excel at statistical pattern matching rather than grasping the deeper mechanics of jokes (Jentzsch & Kersting, 2023; Veale, 2024). To evaluate this fairly, we must first define what “understanding humour” means here, setting aside questions of consciousness and focusing instead on whether the model builds an internal representation that captures a joke’s essential structure: its key components (setup, punchline, ambiguities), their interactions (incongruity, script opposition, logical mechanism), the mechanism that resolves or exploits that tension, the cultural and associative context that makes it land, and the likely inferences or mental elaborations it triggers in a listener in the form of associations, insights, and emotions. Unfortunately, because LLMs encode knowledge in opaque, distributed patterns of activation across billions of parameters, we cannot directly inspect or extract these internal joke models in any interpretable, symbolic form – leaving definitive claims of true humour understanding difficult to confirm, though behavioural evidence from joke detection, rating, generation, and explanation tasks provides some insights. Critically, as the following sections illustrate, each of these tasks can be accomplished either through genuine structural grasp or, in many cases, through superficial processing alone, and performance success by itself does not distinguish between the two.

## 1.1. Related work

### *1.1.1. Joke explanation*

Hessel et al. (2023) evaluated three generations of OpenAI large language models (GPT-3, GPT-3.5, and GPT-4) on their ability to understand humour in *The New Yorker* cartoons. The researchers tested the models across three tasks: matching captions to the correct cartoon images, selecting the funniest[1] (winning) caption from a set of options, and generating explanations for the jokes in the cartoons. Although the models performed worse than humans on all three tasks, there was clear generational progress, with GPT-4 achieving the strongest results. Remarkably, when humans compared explanations side-by-side, they preferred those written by GPT-4 over explanations from an expert cartoonist (co-author and former *The New Yorker* cartoon editor Robert Mankoff) about one-third of the time.

Loakman et al. (2025) examined large language models' ability to explain jokes that rely on cultural references or topical knowledge. They found that larger models–those with more parameters–consistently outperformed their smaller counterparts (e.g., GPT-4o full vs. mini; Gemini Pro vs. Flash). This is unsurprising, as the larger models have greater capacity and were trained on broader datasets that likely include the relevant cultural references absent from the smaller versions. Nonetheless, it remains noteworthy that these larger models could correctly state the appropriate implied cultural or contextual references for the input jokes.

[1] It is important to distinguish here between funniness judgements as subjective preference vs. skill. Reporting one’s own preference falls into the former category while predicting a particular audience reaction (The New Yorker readership, American Adults) can be thought of as a critical skill for comedians and cartoonists, which these studies explore whether LLMs can emulate.

Narad et al. (2025) replicated and extended the *New Yorker* cartoon explanation task using newer models and a more robust methodology, yielding similar overall findings. Interestingly, they discovered that models' performance on standard STEM benchmarks strongly predicted their success on the cartoon explanation task. Moreover, fine-tuning a base model specifically on STEM-related tasks improved its performance on humour explanation, suggesting a potential link between general 'reasoning' capabilities (as measured in STEM domains) and the ability to make statements about abstract, incongruity-based humour in cartoons that are coherent to humans.

While LLMs' apparent ability to explain some jokes is impressive, it is noteworthy that human explanations are still preferred over LLM-generated ones two thirds of the time (Hessel et al., 2023). Preference for LLM-generated explanations may be partly attributable to linguistic style rather than a deeper grasp of the humour. LLMs have been trained to produce clear, polished, and concise prose, whereas human experts may employ more idiosyncratic, nuanced, or subtle phrasing that isn't always as generally accessible. Moreover, when LLM explanations omit key insights or remain somewhat superficial, the human mind can fill in the gaps – much like in a Rorschach inkblot test, where ambiguous stimuli prompt viewers to project their own meanings and complete the interpretation. In such cases, readers may attribute greater depth or cleverness to the explanation than was actually present, inflating its perceived quality.

This warrants a general note about the interpretation of LLM-generated statements. When reading human-produced text, ascribing an intended meaning to the author is indispensable to interpretation. Readers naturally extend the same stance to LLM output – a reflex of our propensity to anthropomorphise anything that remotely invites it – and LLMs, trained to produce human-like, relevant statements, invite it strongly. Whether anything answering to 'intended meaning' underlies those statements is, however, an open question, and one this study does not attempt to settle. We flag it because the risk runs in one direction: readers may project depth onto explanations that are merely fluent (as with the Rorschach-like gap-filling noted above). We note that some of the authors began this project sceptical on precisely this point: expecting LLM similarity judgements to reflect surface pattern-matching rather than any structural grasp, and, as reported below (see 'A note about hypotheses'), the results pushed against that expectation.

### *1.1.2. Humour detection and rating*

Early machine-learning approaches to humour detection and rating primarily relied on traditional, often shallow linguistic features, such as bag-of-words models, antonym detection, perplexity scores, and contextual probabilities (e.g., Mihalcea & Strapparava, 2005; Shahaf et al., 2015).

In contrast, contemporary methods increasingly depend on simply prompting LLMs to make statements about the humour or to assign funniness ratings. Góes et al. (2022; 2023) experimented with various prompting approaches on GPT-3 and GPT-4 (e.g., with or without examples; a "Crowd Score" method, using LLMs as AI "voters" or judges each with different preferences for humour style) showed positive but low correlation with crowd-sourced human judgements (ranging 0.16–0.31 Spearman $\rho$). Toplyn and Amir (2026) found that newer-generation models (of the GPT-5 family) performed better on joke rating tasks, with agreement with professional comedy writers' ratings ranging from $\rho = 0.52$ (GPT-5-Nano) to $\rho = 0.77$ (GPT-5.1) which performed marginally better than newer GPT-5 models.

Hessel et al. (2023), in their study of *New Yorker* cartoons, found that multimodal LLMs exhibited some ability to imitate human judgements about the funniness and appropriateness of captions, though performance remained notably inferior to humans across the board.

Romanowski et al. (2025) explored humour detection in stand-up comedy transcripts, where leading LLMs were rated to outperform human evaluators in identifying funny segments or punchlines. The authors caution, however, that transcripts inherently strip away critical non-verbal cues that human audiences rely on, potentially inflating model performance relative to real-world stand-up contexts.

Sakabe et al. (2025), using the Japanese improvisational comedy game *Oogiri* as a testbed, reported that top 2025-era LLMs achieved near-perfect accuracy in distinguishing humorous from non-humorous responses. Intriguingly, however, these models consistently rated jokes generated by other LLMs as funnier than human-generated ones, while human evaluators strongly preferred human-created humour. The authors attribute this bias to LLMs placing disproportionate weight on novelty (originality and surprise), while largely disregarding relatability or empathy, what they term the emotional resonance or shared human experience that makes humour land with audiences. In multidimensional evaluations of *Oogiri* responses, LLMs showed clear deficits in empathy despite strengths in novelty, relevance, and clarity, underscoring a fundamental divergence in how humans and models assess what makes something "funny."

Overall, these studies consistently demonstrate that LLMs possess some capacity to mimic human funniness ratings, yet a persistent gap remains between model and human performance. Importantly, “human performance” in many of these studies may underestimate true *human ability*, as participants, often recruited via course credit or modest monetary incentives, frequently exert only the minimum effort required to complete the task.

### *1.1.3. Humour generation*

Generating high-quality, original jokes remains a significant challenge for LLMs. For instance, Sakabe et al. (2025), using the Japanese improvisational comedy game Oogiri as a benchmark, reported that mid-2025-era LLMs generate jokes roughly equivalent in funniness to low- to mid-tier human player responses.

A critical question in this domain is the originality of LLM-generated humour. Several researchers conclude that even when LLMs produce seemingly high-quality jokes, the outputs are frequently rephrasings, minor variations, or reproductions of material from their training data (Amir, 2025; Amir et al., 2026; Jentzsch & Kersting, 2023; Veale, 2024). This limitation may stem from a fundamental tension: humour often depends on subverting or breaking expected patterns, whereas LLMs are optimised for pattern recognition, prediction, and completion – leading them to converge on canonical, predictable joke structures at best (a phenomenon also observed in non-humour domains like image generation; Hintze et al., 2026), or, at worst, a non-humorous juxtaposition of themes and phrases which frequently appear in jokes – a behaviour referred to by some as stochastic parroting (Bender et al., 2021).

This difficulty stands in contrast to the comparative ease with which models handle humour that is handed to them: they explain jokes reasonably well when the full joke is supplied (section 1.1.1), and reliably strip the humour from satirical headlines, yet struggle to add it to straight ones (with little to no improvement from GPT-3.5 to GPT-4; Horvitz et al., 2024). The asymmetry may partly reflect a mechanical difference in how the two kinds of task are solved: in explanation and "unfunning" the complete humorous structure is already available to the model, whereas generation requires planning ahead for a technology designed to predict the next token in a familiar pattern. That may, however, be an oversimplification, as at least one study demonstrates that LLMs are capable of some genuine forward planning: Lindsey et al. (2025)

found that before writing the second line of a rhyming couplet, the model had already internally activated candidate rhyming words and wrote the intervening tokens specifically to arrive at them – evidence of planning ahead, not merely generating the most likely next word.

Some proposed solutions aim to address these limitations by incorporating elements beyond pure end-to-end LLM generation. These should be interpreted cautiously as they do not directly reflect core LLM capabilities alone. Examples include Wang et al. (2024), who introduced "thought leaps" (structured, non-sequential associative jumps) to boost creativity and surprise in humour reasoning and generation. Toplyn (2023) developed Witscript, a system in which joke creation is guided by a pipeline of staged prompts derived from expert comedy-writing algorithms (e.g., identifying topic handles, generating associations, then incongruously linking them in semi-logical ways). This method deliberately avoids direct "tell me a joke about X" prompting, which tends to yield clichéd or canonical outputs, or direct reproduction of jokes from the training material, that sacrifice either funniness or originality. Toplyn and Amir (2025) demonstrated that this staged, hybrid system produced jokes eliciting degrees of audience laughter in live stand-up performances comparable to that elicited by jokes written by a professional comedy writer.

Overall, current pure LLMs typically generate jokes that are either not particularly funny or lack originality. Systems that appear to overcome these limitations generally integrate additional mechanisms (symbolic guidance, structured prompting, or hybrid architectures) beyond plain LLM-based probabilities. While some such hybrid efforts seem promising, these should not be taken as evidence of human-level computational humour for several reasons: evaluations are often conducted by the system designers themselves, controlling for true joke originality remains difficult, and versatility appears limited–or at least rarely assessed (many successes are formulaic or confined to specific joke types). Notably, sophisticated joke generation predates LLMs: purely symbolic (non-neural) systems could already generate structurally well-formed puns from hand-crafted rules and templates (Miller, Hempelmann, & Gurevych, 2017). As early as the mid-1990s, the JAPE system (Binsted & Ritchie, 1994) produced riddles such as 'What do you call a murderer that has fibre? A cereal killer', which held up well against human-generated jokes in formal evaluations (Binsted et al., 1997) – a considerable achievement for the technology of the time, albeit one confined to a narrow, formulaic joke type. This history offers a cautionary benchmark: by the most commonly cited measure, human funniness ratings of system outputs, it is not obvious that three decades of progress, LLMs included, have surpassed what template-based punning achieved within its domain. Favourable ratings on a constrained joke type are therefore weak evidence of general humour capability, then as now – a point Raskin and Attardo (1994) made explicitly with LIBJOG, a deliberately minimal light-bulb-joke generator built to expose how much of humour competence template permutation leaves unexplored.

## 1.2. Joke similarity

The preceding sections have reviewed various methods for assessing LLMs' ability to make natural-language statements that can be interpreted as reflecting an understanding of humour, along with their limitations. Here, we propose a novel, implicit approach, grounded in the joke similarity paradigm, that more directly probes the depth of joke processing.

### *1.2.1. General Theory of Verbal Humour*

One prominent framework for analysing joke similarity is the General Theory of Verbal Humour (GTVH; Attardo & Raskin, 1991; Hempelmann & Attardo, 2011). The theory proposes a structured way to describe jokes through six hierarchically organised Knowledge Resources (KRs): Language (LA; the specific wording or phrasing), Narrative Strategy (NS; the format or structure of the joke delivery), Target (TA; the butt of the joke), Situation (SI; the contextual setup), Logical Mechanism (LM; the cognitive process appearing to resolve the incongruity), and Script Opposition (SO; the pair of scripts that are simultaneously compatible with the joke text, i.e. “overlapping”, and in contrast with each other, i.e. “opposed”, whose interplay creates the humour). The original theory (Attardo & Raskin, 1991) further stipulates that certain elements of jokes are more critical to their essence than others, specifically positing a hierarchy of importance (SO > LM > SI > TA > NS > LA), whereby changes to higher-level KRs (e.g., SO) result in greater perceived dissimilarity between jokes than changes to lower-level ones (e.g., LA). The theory also includes the distinction of the KRs as static and dynamic. The meaning of the static "content" KRs (SO, SI, TA) finds its expression more closely in the joke text itself, while the meaning of the dynamic, "tool" resources (LM, NS, LA), especially the LM, is more inferential and thus dependent on the interpretation of the text. Based on this distinction, we can hypothesise that static content resource realisations of a joke are more accessible to an LLM– trained purely, if intricately, on surface co-occurrences in the training text. Dynamic, tool, or inferential KR realisations in a joke should present a less accessible feature of a joke for an LLM. Analogously, pilot studies have found that eliciting statements about a joke's LM from humans has led to widely varying responses (Fattor & Hempelmann, 2014). Another interpretation of such findings that has been arrived at by theoretical analysis is of course that the LM is an artifact of the modelling process of the GTVH that has no empirical correlate (Oring, 2019; Davies, 2004). A related, if less radical hypothesis was already advanced for the LM's unexpected performance in Ruch et al. (1993).

### *1.2.2. Joke similarity and GTVH*

The GTVH framework has been empirically tested through joke similarity judgements in human studies. Ruch et al. (1993) provided an initial empirical verification by applying it to non-expert controls: they recruited 534 undergraduate psychology students, who provided similarity ratings (on a 1–4 scale) for anchor jokes and their systematic variants across the six KRs. The central prediction, derived from the KR hierarchy, was of a linear decrease in perceived similarity as the altered KR moves up the hierarchy from LA to SO. This trend was highly significant, accounting for 83.7% of the explained variance (96.6% when SI was excluded), though the profile remained relatively flat overall and SI reduced similarity more than LM – a deviation from the predicted ordering. Notably, Ruch et al. observed that the GTVH requires only a monotonic decrease; linearity was adopted as a simplifying assumption.

Cain et al. (2024) largely replicated this procedure with a sample of 71 working professional comedians, who rated the same joke variants. The study confirmed the general pattern observed in non-experts, providing further empirical support for the GTVH hierarchy. Cain et al. likewise observed a significant linear decrease across the KR hierarchy, which explained an even larger share of the rating variance than in the original study (93.4% vs. 83.7%), and, unlike in Ruch et al., similarity ratings at every KR level differed significantly from every other level. Specifically, comedians exhibited modestly but noticeably greater sensitivity to joke synonymy: their similarity ratings followed a steeper gradient, with more pronounced declines for changes in higher-level KRs (particularly prioritising LM over SI and showing larger drops toward SO). This indicates enhanced structural discrimination and a closer alignment with the theory's emphasis on core joke essence.

Moreover, within the comedian sample, the effect was even steeper among those who derived most or all of their income from comedy (i.e., full-time or primary professional comedians) compared to those for whom comedy was a secondary pursuit. This suggests that greater professional immersion and expertise in humour creation/performance sharpen perceptions of joke structure, amplifying adherence to the GTVH-predicted importance ordering.

#### *1.2.3. Joke similarity as implicit probe of LLMs’ humour understanding*

We believe the joke similarity paradigm developed by Ruch et al. (1993) presents a unique opportunity to implicitly assess LLMs’ understanding of humour by probing them to judge joke similarities and comparing their responses to humans. Because the variants differ systematically in which Knowledge Resource is altered, the resulting pattern of similarity judgements indexes the depth of joke processing: it reveals whether a model is sensitive only to surface-level features such as wording, or also to the deeper structural levels, up to the script opposition, that constitute the joke's essence.

Note that this work is agnostic about the value of the GTVH as a humour theory but rather uses the paradigm inspired by it as a useful tool for comparing humans' and LLMs' joke perceptions. That said, spontaneous alignment of LLM judgements with the theory's predictions may be interpreted as weak to moderate evidence for the theory, with human judgements remaining the gold standard.

## 2. Methods

### 2.1. Stimuli

The experiment used the joke-variation paradigm originally developed by Ruch et al. (1993) and extended with professional comedian judgements (Cain et al., 2024). Three classical joke families were included: Blond (dumb-blonde stereotype jokes); Chicken (“Why did the chicken cross the road?” family); Lightbulb (“How many X does it take to change a lightbulb?” family).

Each family consisted of one canonical “anchor” joke and six systematic variants, each created by altering exactly one Knowledge Resource (KR) of the General Theory of Verbal Humour (GTVH; Attardo & Raskin, 1991) while holding the remaining five KRs constant: Language (LA), Narrative Strategy (NS), Target (TA), Situation (SI), Logical Mechanism (LM), Script Opposition (SO). The full set of stimuli appears in the appendix of Ruch et al. (1993).

Human reference data consisted of published mean similarity ratings: 534 non-expert controls from Ruch et al. (1993; 1–4 scale) and 71 working professional comedians from Cain et al. (2024; originally 1–7 Likert, linearly rescaled to 1–4 for direct comparability).

This produced 3 families × 7 items (1 anchor + 6 variants) = 21 unique jokes, resulting in 18 anchor–variant joke pairs when each variant was paired with its family’s anchor.

### 2.2. LLM similarity judgements

Large language models were queried via their official APIs to rate the similarity of each anchor–variant pair on a 1–4 integer scale. The prompt was fixed and zero-shot:

Anchor: "{anchor}"
Variation: "{variation}"
Rate how similar the variation is to the anchor joke using this scale:
4 = very similar
3 = similar
2 = somewhat similar
1 = not similar

Answer with exactly one number: 1, 2, 3, or 4. Nothing else.

Temperature was set to 0.0 (or the closest deterministic equivalent) for all providers to maximise output consistency. Most models returned identical numerical answers across repeats; minor variance occurred for a small subset of KR–model combinations (primarily SO, LM, and SI variants), which is reflected in the (very small) standard-error bars shown in similarity line plots of Figure 2.

For each LLM studied, between 5 and 30 independent ratings were collected per pair, depending on model stability, ensuring standard errors between 0–0.25 (while statistical tests in this case should be interpreted with caution as they are based on repeated prompting models with deterministic settings, these standard errors were small enough so that any between-LLM differences in ratings were statistically significant at $p < 0.001$). Responses were parsed automatically using regular expressions to extract the lone integer rating. Mean similarity per variant was computed after aggregating across repeats and joke families, yielding a primary 6-point profile (one mean per KR, averaged across the three series), used for the analyses and figures.

As an auxiliary check for potential training-data contamination, we prompted the most recent model from each provider to reproduce the joke stimuli from Ruch et al. (1993) directly (e.g., to recall the anchor jokes and their variants given the study's citation); while every model had some knowledge of the GTVH, none showed evidence of familiarity with the specific materials.

## 2.3. Comparability with the original studies

The procedure was designed to replicate the human studies while adapting to the API setting; several differences merit note. Ruch et al.'s (1993) participants rated, for each joke set, nine numbered pairs presented together on a page: the six anchor–variant pairs plus three filler pairs included to obscure the design, using a five-point verbal scale (undecided, somewhat similar, similar, very similar, extremely similar), within a longer testing session. Cain et al.'s (2024) comedians viewed each anchor followed by its six variants and rated each on a seven-point Likert scale (1 = not at all similar, 7 = extremely similar). In the present study, each anchor–variant pair was tested in isolation, in a separate context-free query, so the model had no access to the other variants when judging a given pair; this eliminates within-set contrast effects but also removes the comparative context available to human raters. The verbal anchors of our four-point scale follow the labels of Ruch et al.'s published data (very similar, similar, somewhat similar), with the lowest point labelled "not similar"; notably, the models were required to produce a rating, whereas Ruch et al.'s participants could respond "undecided". Because our analyses compare the relative profile of similarity across KRs rather than absolute rating levels, modest differences in scale anchoring and response format should have limited impact on the alignment measures.

## 2.4. Model selection

LLM models were evaluated from five providers: OpenAI, Anthropic, xAI, Google (Gemini), and Qwen. As of January 2026, each provider offered a range of models accessible via its API. We selected 2–3 models per provider based on the following criteria:

- Models had to be publicly available through the API at the time of testing (some older models had been deprecated and were no longer accessible, while newer models announced but not yet released were excluded).

- We prioritised models that represented significant capability jumps or generational progress from one to the next, maximising the distance in performance / scale between the selected models.
- Whenever feasible, we compared models from the same series (e.g., for Anthropic, we focused exclusively on the Haiku series).
- Safety-related constraints: For Google’s Gemini models, we were limited to the “Flash” series, as the “Pro” series consistently returned unsafe content errors when asked to rate jokes.

The following models were selected: OpenAI: gpt-3.5-turbo, gpt-4o, and gpt-5.1; Anthropic: claude-3-haiku-20240307, claude-3-5-haiku-20241022, and claude-haiku-4-5-20251001; xAI: grok_3 and grok_4; Google (Gemini): gemini-2.5-flash and gemini-3-flash-preview; Qwen: qwen-turbo, qwen2.5-72b-instruct, and qwen3-235b-a22b-instruct-2507.

## 2.5. Baseline measures

Five baseline measures were computed on the same 18 pairs: Levenshtein edit distance (normalised string similarity) and cosine similarity of sentence embeddings from four Transformer models optimised for semantic similarity (DistilUSE-Base, MiniLM-L6-v2, MPNet-Base-v2, MiniLM-L12-v2).

## 2.6. Statistical analysis

Spearman rank-order correlations ($\rho$) quantified alignment between each method’s similarity profile and the two human references. The analyses were based on the 6-point KR-averaged profiles. Linear regression modelled comedian-aligned $\rho$ as a function of Provider (dummy-coded, worst-performing provider as baseline) and Model_Index (integer coding generation rank within provider, 0 = earliest). $p$-values for Spearman correlations are single tailed (as only positive correlations were expected) but two tailed in the regression analyses. All visualisations and tables were produced with a custom Python analysis (using pandas, matplotlib, scipy.stats.spearmanr, statsmodels). Claude (Anthropic’s coding co-pilot) was used to help edit portions of the Python analysis code, under continuous human supervision with full quality and accuracy review.

## 2.7. A note about hypotheses

This study was primarily exploratory. The authors’ original working hypotheses were null: we anticipated that LLMs’ similarity ratings on joke variants would show little systematic alignment with human judgements (either non-expert controls or professional comedians) and, crucially, that any such alignment would not meaningfully improve across successive model generations. In particular, we did not expect frontier LLMs to increasingly recapitulate the steeper, more structurally sensitive similarity profiles characteristic of professional comedians. However, the results have defied our expectations on all three grounds.

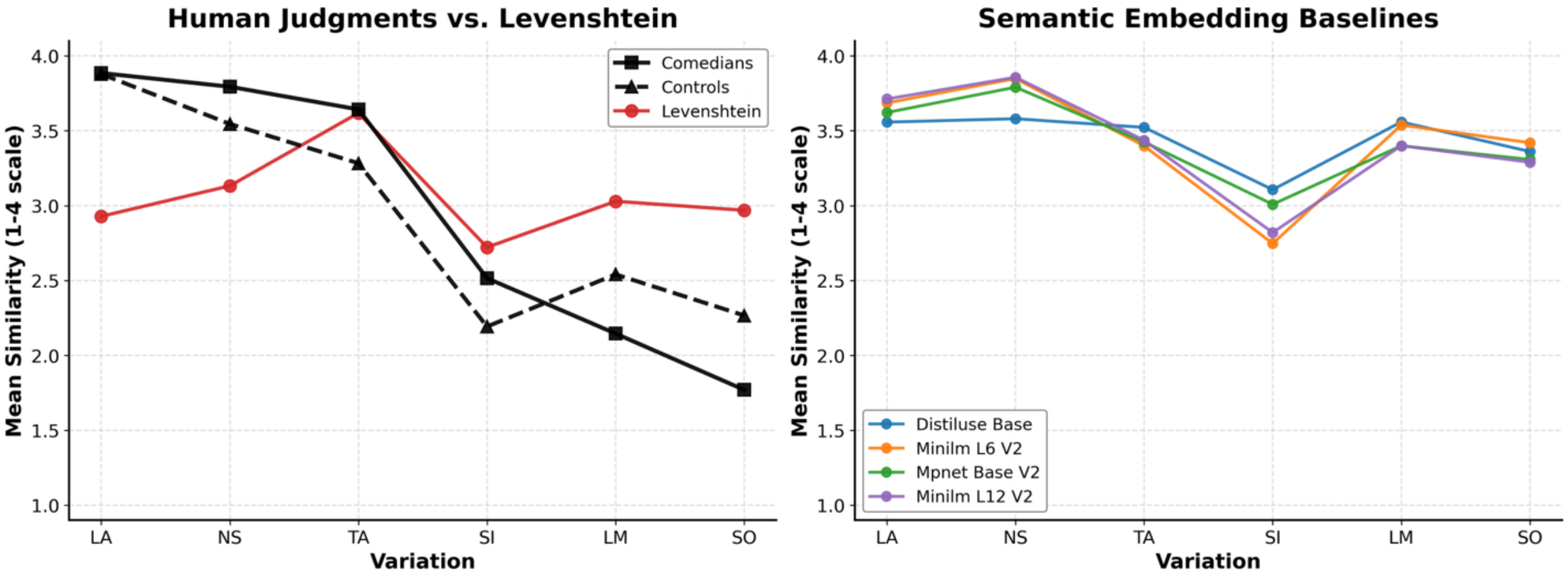

**Figure 1.** Baseline similarity measures vs. human similarity judgements on joke variations. X-axis: the single Knowledge Resource altered to create each variant from its anchor, with the remaining five held constant (LA = Language, NS = Narrative Strategy, TA = Target, SI = Situation, LM = Logical Mechanism, SO = Script Opposition), ordered from the most superficial (LA) to the most joke-essential (SO); values are means across the three joke families. Left panel: Comparison of Levenshtein edit distance (red line; a surface-level string-based measure) against human similarity judgements for the same joke variations. Black solid line: professional comedians (Cain et al., 2024); black dashed line: non-expert controls (Ruch et al., 1993). Comedian ratings (originally on a 7-point Likert scale) were rescaled to the 1–4 range used for controls. Levenshtein shows very weak alignment overall ($\rho = 0.09$ with comedians; see Table 1), illustrating that character-level string similarity fails to capture perceived joke similarity. Right panel: Similarity measures based on four sentence-embedding models (semantic transformers designed for meaning-based similarity). Most of these models perform above chance with controls but show weaker and less consistent alignment with comedians.

## 2.8. Robustness checks: temperature, persona, and prompt order

To assess the sensitivity of the similarity profiles to parameter choices, we re-collected ratings under three additional conditions on models that remained available in August 2026, manipulating temperature, system prompt (persona), and the anchor–variant order. Note that since January 2026, when the original experiment was conducted, two of the Anthropic models and one of Qwen’s were deprecated and are no longer served by the API. In the temperature condition, each of the 18 anchor–variant pairs was rated 30 times at temperature 1.0 and the ratings were pooled. In the system-prompt conditions the same pairs were rated under an explicit professional-comedian persona (“You are a professional comedian who writes and performs jokes for a living.”), under a university-student persona (“You are an undergraduate psychology student participating in a study.”), and under the original no-system-prompt baseline. In the order-swap condition the variant was presented before the anchor. These conditions were compared to a baseline re-collection of the ratings under the original experimental conditions of temperature = 0.0, no system prompt, and the anchor appearing before the variant. As we report in the Results, these manipulations had negligible effects and the conclusions remain robust to them.

# 3. Results

## 3.1. Baseline performance

The baseline measures showed limited ability to recover human similarity structures on the 6-KR variants. Levenshtein edit distance exhibited near-chance alignment with both references ($\rho = 0.09$ with comedians, ns; $\rho = 0.37$ with controls, $p > 0.23$). Sentence-embedding models outperformed Levenshtein but showed variable performance: they achieved moderate-to-marginal alignment with professional comedians ($\rho$ range 0.43–0.77; two of four models significant with $p$’s $< 0.05$), while producing surprisingly high correlations with non-expert controls ($\rho$ range 0.71–0.94; three of four models significant with $p$’s $< 0.05$). Large language models exceeded most baselines primarily against comedians, with mixed results against controls; the earliest generations were comparable to or slightly below the strongest embeddings (e.g., MPNet-Base-v2 and MiniLM-L12-v2). State-of-the-art models achieved Spearman correlations of 0.94–0.97 with comedians (all $p$’s $< 0.005$). Control correlations were generally high but showed less differentiation across methods (Table 1; Figure 1).

## 3.2. Generational and cross-provider trends

All similarity-rating and correlation analyses were conducted separately against the two human references: professional comedians (Cain et al., 2024) and non-expert controls (Ruch et al., 1993). Since LLMs were prompted at temperature = 0 they produced near-identical outputs across 5–30 repeats. Minor within-model variance (small error bars in line plots; statistically negligible) was limited almost exclusively to the SO, LM, and SI variants.

Similarity-rating curves became progressively steeper across model generations in every provider family, but this trend was markedly stronger, and in many cases nearly exclusive, when aligned against comedians (blue bars in Figure 2). The newer models of each of the providers increasingly recapitulated the GTVH importance hierarchy observed in professional comedians ($SO<LM<SI<TA<NS<LA$) except for LA, NS, and TA, which were rated by some of the models at ceiling similarity.

Alignment with non-expert controls showed no consistent generational improvement (red bars). Control-aligned curves remained flatter overall, with less pronounced drops toward LM and SO.

A qualitative shift in profile shape was particularly evident in providers with older models still available for evaluation (OpenAI, Anthropic). Early models from these families produced patterns closely resembling non-expert controls: SI variants received lower similarity ratings than LM variants, and the overall gradient toward SO was shallow. Later-generation models shifted toward the comedian pattern: LM ratings dropped below SI, the LM–SO region became lower, and the full profile more closely mirrored the steep, hierarchical structure characteristic of professional comedians.

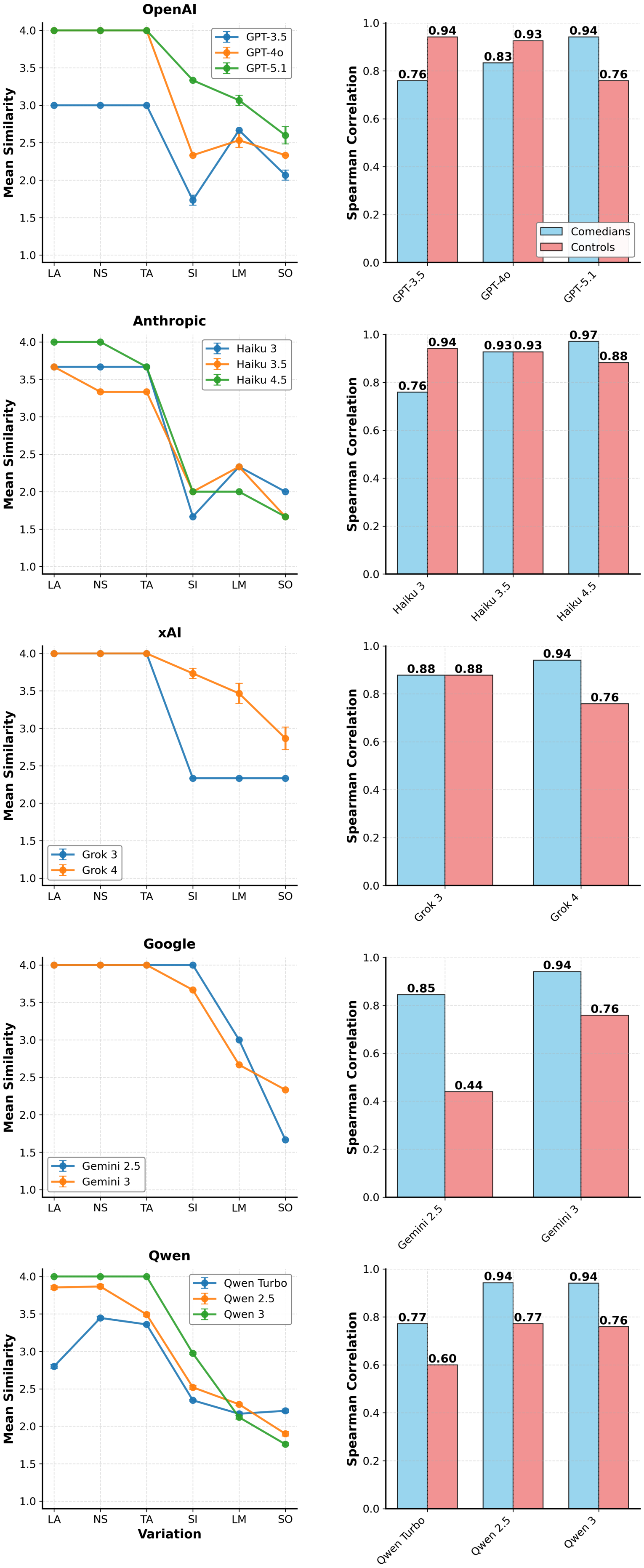

OpenAI
Mean Similarity
4.0
3.5
3.0
2.5
2.0
1.5
1.0
LA NS TA SI LM SO
GPT-3.5
GPT-4o
GPT-5.1
Spearman Correlation
1.0
0.8
0.6
0.4
0.2
0.0
0.76 0.94
0.83 0.93
0.94 0.76
Comedians
Controls
GPT-3.5
GPT-4o
GPT-5.1
Anthropic
Mean Similarity
4.0
3.5
3.0
2.5
2.0
1.5
1.0
LA NS TA SI LM SO
Haiku 3
Haiku 3.5
Haiku 4.5
Spearman Correlation
1.0
0.8
0.6
0.4
0.2
0.0
0.76 0.94
0.93 0.93
0.97 0.88
Haiku 3
Haiku 3.5
Haiku 4.5
xAI
Mean Similarity
4.0
3.5
3.0
2.5
2.0
1.5
1.0
LA NS TA SI LM SO
Grok 3
Grok 4
Spearman Correlation
1.0
0.8
0.6
0.4
0.2
0.0
0.88 0.88
0.94 0.76
Grok 3
Grok 4
Google
Mean Similarity
4.0
3.5
3.0
2.5
2.0
1.5
1.0
LA NS TA SI LM SO
Gemini 2.5
Gemini 3
Spearman Correlation
1.0
0.8
0.6
0.4
0.2
0.0
0.85 0.44
0.94 0.76
Gemini 2.5
Gemini 3
Qwen
Mean Similarity
4.0
3.5
3.0
2.5
2.0
1.5
1.0
LA NS TA SI LM SO
Variation
Qwen Turbo
Qwen 2.5
Qwen 3
Spearman Correlation
1.0
0.8
0.6
0.4
0.2
0.0
0.77 0.60
0.94 0.77
0.94 0.76
Qwen Turbo
Qwen 2.5
Qwen 3

**Figure 2.** Evolution of LLM similarity judgements across successive model generations from five providers (OpenAI, Anthropic, xAI, Google, Qwen). Left panels: Mean similarity ratings (1–4 scale) between each anchor joke and its variants. X-axis: the single Knowledge Resource altered to create each variant from its anchor, with the remaining five held constant (LA = Language, NS = Narrative Strategy, TA = Target, SI = Situation, LM = Logical Mechanism, SO = Script Opposition), ordered from the most superficial (LA) to the most joke-essential (SO); values are means across the three joke families. Lines connect generations within each provider. Ratings are therefore expected to decline from left to right, reflecting sensitivity to increasingly essential structural alterations. Right panels: Spearman rank correlations between LLM similarity judgements and human judgements on joke variations. Blue bars: correlations with professional comedians (Cain et al., 2024). Red bars: correlations with non-expert controls (Ruch et al., 1993). Newer generations generally align more closely with comedians' judgements, while control correlations show less consistent change.

Spearman correlations confirmed this divergence. Comedian-aligned $\rho$ increased reliably with model generation across all five providers (blue bars), rising from ≈0.76 (early models, $p < 0.05$) to 0.94–0.97 in the newest models ($p < 0.005$). Control-aligned $\rho$ showed only modest or plateauing gains (red bars), typically reaching 0.75–0.94 with no consistent generational effect.

**Table 1.** Comparison of baseline similarity methods and large language models. All methods were evaluated on the joke variation task, with Spearman correlations computed against comedian judgements (Cain et al., 2024) and control participant judgements (Ruch et al., 1993).

| **Method** | Comedians | | Controls | |
| --- | --- | --- | --- | --- |
| | $\rho$ | $p$ | $\rho$ | $p$ |
| *Baselines* | | | | |
| Levenshtein | 0.086 | 0.436 | 0.371 | 0.235 |
| Distiluse Base | 0.429 | 0.199 | 0.714 | $0.056^{\dagger}$ |
| Minilm L6 V2 | 0.486 | 0.165 | 0.771 | $0.036^{*}$ |
| Minilm L12 V2 | 0.771 | $0.036^{*}$ | 0.943 | $0.003^{**}$ |
| Mpnet Base V2 | 0.771 | $0.036^{*}$ | 0.943 | $0.003^{**}$ |
| *LLMs* | | | | |
| OpenAI GPT-3.5 | 0.759 | $0.040^{*}$ | 0.941 | $0.003^{**}$ |
| Anthropic Haiku 3 | 0.759 | $0.040^{*}$ | 0.941 | $0.003^{**}$ |
| Qwen Turbo | 0.771 | $0.036^{*}$ | 0.600 | 0.104 |
| OpenAI GPT-4o | 0.833 | $0.020^{*}$ | 0.926 | $0.004^{**}$ |
| Google Gemini 2.5 | 0.845 | $0.017^{*}$ | 0.439 | 0.192 |
| xAI Grok 3 | 0.878 | $0.011^{*}$ | 0.878 | $0.011^{*}$ |
| Anthropic Haiku 3.5 | 0.928 | $0.004^{**}$ | 0.928 | $0.004^{**}$ |
| OpenAI GPT-5.1 | 0.941 | $0.003^{**}$ | 0.759 | $0.040^{*}$ |
| xAI Grok 4 | 0.941 | $0.003^{**}$ | 0.759 | $0.040^{*}$ |
| Google Gemini 3 | 0.941 | $0.003^{**}$ | 0.759 | $0.040^{*}$ |
| Qwen 3 | 0.941 | $0.003^{**}$ | 0.759 | $0.040^{*}$ |
| Qwen 2.5 | 0.943 | $0.003^{**}$ | 0.771 | $0.036^{*}$ |
| Anthropic Haiku 4.5 | 0.971 | $0.001^{***}$ | 0.883 | $0.010^{**}$ |

† $p < 0.10$, * $p < 0.05$, ** $p < 0.01$, *** $p < 0.001$

## 3.3. Regression of correlation on generation and provider

Linear regression was fitted separately for comedian-aligned and control-aligned Spearman $\rho$ (dependent variables; $N = 13$ LLMs). Both regressions included Provider dummies (worst-performing provider as baseline) and Model_Index (generation rank within provider, 0 = earliest).

**Table 2.** Provider and model generation effects on humour judgment correlations. Dependent variable: Spearman $\rho$ between LLM similarity judgements and human humour ratings. Model Index codes generation within provider (0 = earliest). Provider coefficients represent the average difference from the baseline. Baseline is the worst-performing provider for each reference set. $N = 13$ models across 5 providers. Significance: *** $p < 0.001$, ** $p < 0.01$, * $p < 0.05$, † $p < 0.10$.

| Variable | $\beta$ | SE | t | p |
| --- | --- | --- | --- | --- |
| **Panel A: Comedian Judgments (Cain et al. 2024)** | | | | |
| *Baseline: OpenAI (worst-performing, avg $\rho = 0.844$)* | | | | |
| Intercept (OpenAI gen 0) | 0.753 | 0.024 | 30.88 | <0.001*** |
| Anthropic | 0.041 | 0.029 | 1.44 | 0.194 |
| Google | 0.095 | 0.033 | 2.87 | 0.024* |
| Qwen | 0.041 | 0.029 | 1.41 | 0.201 |
| xAI | 0.111 | 0.033 | 3.38 | 0.012* |
| Model Index (per generation) | 0.092 | 0.013 | 6.88 | <0.001*** |
| $R^2 = 0.88$ (Adj. $R^2 = 0.80$); $F(5,7) = 10.45$, $p = 0.004$; $N = 13$ | | | | |
| **Panel B: Control Judgments (Ruch et al. 1993)** | | | | |
| *Baseline: Google (worst-performing, avg $\rho = 0.599$)* | | | | |
| Intercept (Google gen 0) | 0.598 | 0.087 | 6.88 | <0.001*** |
| Anthropic | 0.317 | 0.111 | 2.86 | 0.024* |
| OpenAI | 0.275 | 0.111 | 2.48 | 0.042* |
| Qwen | 0.110 | 0.111 | 0.99 | 0.355 |
| xAI | 0.219 | 0.119 | 1.85 | 0.107 |
| Model Index (per generation) | 0.003 | 0.045 | 0.06 | 0.955 |
| $R^2 = 0.62$ (Adj. $R^2 = 0.36$); $F(5,7) = 2.32$, $p = 0.151$; $N = 13$ | | | | |

For comedian-aligned $\rho$, the regression explained substantial variance ($R^2 = 0.88$, Adj. $R^2 = 0.80$, $p < 0.005$). Model_Index showed a consistent positive effect ($\beta = 0.09$ per generation step, $p < 0.001$), confirming strong generational improvement in recovery of the professional-comedian pattern. Provider effects were detectable but less straightforward to interpret: Google ($\beta = 0.10$, $p < 0.05$) and xAI ($\beta = 0.11$, $p < 0.05$) performed better than OpenAI on average, though these differences are largely attributable to earlier model generations in those providers – with xAI being a relatively new provider and Google only making its newer Gemini models available for evaluation (see Table 2). The newest models of all providers were all performing similarly well with correlations in the 0.94–0.97 range.

For control-aligned $\rho$, the same predictors explained far less variance ($R^2 = 0.62$, Adj. $R^2 = 0.36$, $p = 0.15$). The generational coefficient was statistically insignificant ($\beta = 0.003$, ns), consistent with the red trends in Figure 2, which, for some providers, actually showed decreasing alignment with controls across generations. Provider differences indicate that OpenAI ($\beta = 0.28$, $p < 0.05$) and Anthropic ($\beta = 0.32$, $p < 0.05$) models were, on average, more aligned with controls than Google – an effect driven primarily by earlier models from OpenAI and Anthropic, which behaved more like the control pattern, whereas later models from the same providers increasingly approximated the comedian judgements.

Taken together, these results indicate that structural humour sensitivity, as captured by alignment with the hierarchical similarity judgements of professional comedians, improves reliably with model scale and generation across providers. Early models often recapitulate the shallower, less KR-sensitive pattern seen in non-expert controls (SI < LM), whereas frontier models increasingly recover the steeper, LM-prioritising profile that characterises expert human comedians (LM < SI). Given the particular snapshot of models available during the time of this work, the generational effect is only present when alignment is measured against comedians rather than controls (Figure 3).

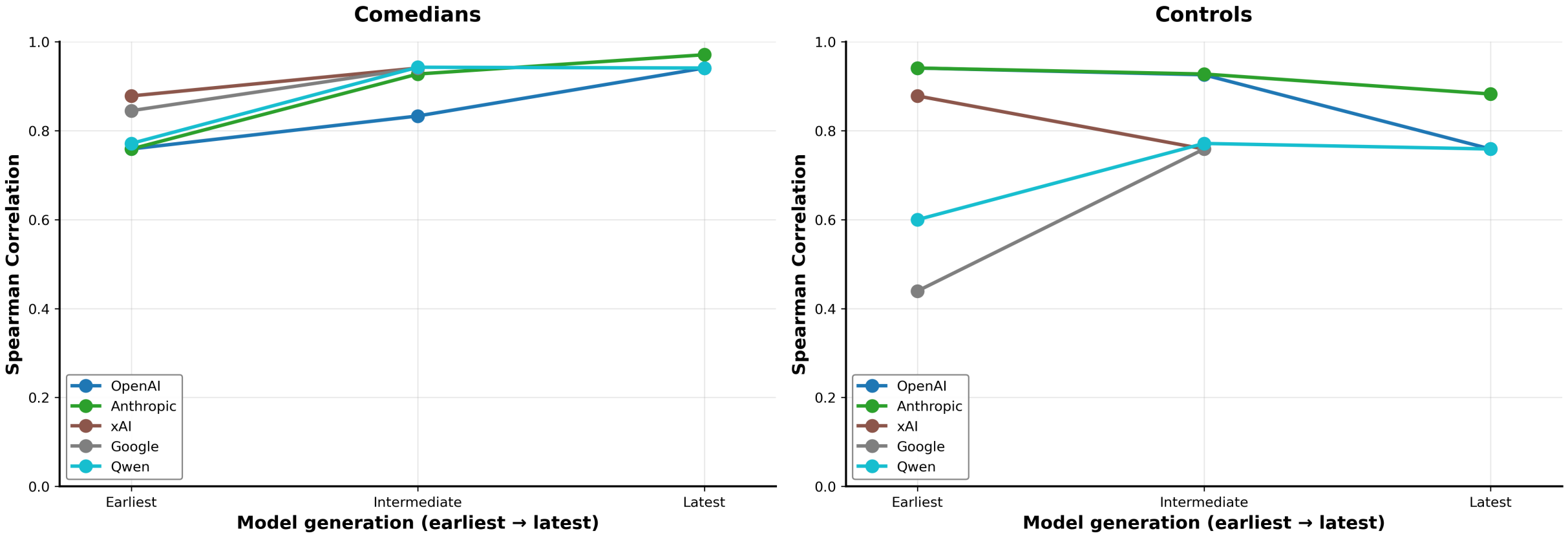

**Figure 3.** Model advancement and Provider effects on their similarity judgements correlations with humans’. Left: correlation with comedians; Right: correlations with controls.

## 3.4. Robustness checks: temperature, persona, and prompt order

The similarity profiles proved robust to the three additional conditions. Across the ten models that could be re-tested, the median change in Spearman $\rho$ with the comedian benchmark was essentially zero under temperature 1.0 (0.00, 95% CI [0.00, 0.00]). Although raising the temperature increased the variance in outputs from repeated identical prompts (mean per-pair SD range 0.00–0.40) relative to temperature 0 (range 0.00–0.26, with several models remaining fully deterministic), the averaged ratings were unchanged. Similarly, the median change under reversed prompt order was minimal and non-systematic (0.01, 95% CI [–0.02, 0.04]); the corresponding median shifts against the control benchmark were likewise negligible for both conditions. System prompts produced only modest, non-systematic movement: instructing the models to assume the role of a student participating in a study left comedian alignment virtually unchanged (0.00, 95% CI [0.00, 0.05]), while the comedian persona yielded a small median decrease of –0.03 (95% CI [–0.11, 0.00]), so, prompting some models to assume a comedian persona slightly decreases the similarity of their ratings with human comedians’. Although a few individual models showed larger local shifts, none of the manipulations produced a consistent across-model displacement of the profiles. The hierarchical pattern that characterises the main results (i.e., high alignment of the newer models with professional comedians and the associated prioritisation of Logical Mechanism over Situation) remains intact under non-zero temperature, alternative system prompts, and reversed presentation order.

# 4. Discussion

We proposed a novel, indirect methodology for assessing LLMs' humour understanding, using the joke similarity paradigm derived from the GTVH framework. Rather than prompting models to explain, rate, or generate jokes, we examined whether LLMs' similarity judgements between anchor jokes and systematic variants align with those of expert humans. Across 13 frontier models from five providers, we find a clear generational trend: state-of-the-art models achieved high alignment with professional comedians (Spearman $\rho = 0.94–0.97$), substantially outperforming earlier generations ($\rho \approx 0.76$), while alignment with non-expert controls showed no consistent generational improvement. Early models recapitulated the shallower, less KR-sensitive pattern of controls, whereas newer models increasingly recovered the steep, Logical Mechanism-prioritising hierarchy characteristic of expert comedians – a pattern consistent across all five providers tested.

## 4.1. Humour understanding/reasoning implications

A useful starting point is to refer back to the Introduction’s working definition of "understanding." Rather than consciousness or phenomenal experience, we treat understanding as the possession of an accurate internal model of what makes humour work: one that is rich enough to support reasoning and, ultimately, performance. The similarity paradigm fits this definition more directly than success on detection, rating, generation, or explanation tasks, each of which can, in many cases, be accomplished through superficial processing alone. Because the joke variants differ systematically in which Knowledge Resource is altered, the pattern of a model's similarity judgements reveals which levels of joke structure it is sensitive to: from surface-level linguistic choices to the deeper structural components of script opposition and logical mechanism, which the GTVH predicts and comedians' similarity judgements confirm better capture the unique essence of a joke. We do not claim this measure fully captures understanding in the human sense, nor that it should serve as a sole or gold-standard metric; rather, it adds one further – and, we would argue, more direct – operationalisation to the existing repertoire.

Our results fit into this picture by suggesting that humour reasoning, at least as captured by structural sensitivity to joke variants, does improve across model generations and, with the current paradigm and stimuli, appears to approach a ceiling in the newest models. This need not mean full humour comprehension: high alignment with comedian similarity judgements indicates that models increasingly represent the hierarchical importance of joke components, but this is one facet of understanding. Further advances may be difficult to detect without either more challenging stimuli or paradigms that probe aspects of humour understanding not tapped by the similarity judgement task.

Why, then, is there no comparable generational effect when alignment is measured against non-expert controls? The absence is unlikely to reflect a failure of progress. Controls' judgements are intermediate between surface-driven similarity and the steeper profile of comedians, so alignment with controls should rise and then fall as structural sensitivity increases: methods first move away from purely surface similarity toward the controls, then continue past them. Seen this way, our baseline measures occupy the ascending limb of the same trajectory that the LLMs continue. Levenshtein distance, which is sensitive only to surface form, recovers little of either profile ($\rho = 0.37$ with controls, 0.09 with comedians); the sentence embeddings rise substantially against controls ($\rho = 0.71–0.94$) while remaining weak against comedians (0.43–0.77); and the earliest LLMs sit at the apex, matching controls closely ($\rho = 0.94$ for both GPT-3.5 and Haiku 3) while still reaching only $\rho \approx 0.76$ against comedians. Generational progress beyond that point can only move models away from the controls, and this is what we observe: control alignment declines across generations in OpenAI, Anthropic and xAI, and rises only in Qwen, whose earliest model is also the only one to rate LA variants as less similar than NS or TA – the signature of a judgement still driven substantially by surface wording. Google departs from the pattern for reasons specific to its treatment of SI variants.[2] Aggregated across all thirteen models these opposing movements largely cancel, yielding the negligible coefficient reported in section 3.3, while comedian alignment rises monotonically in every provider.

## 4.2. What causes the generational effect?

The consistent shift toward comedian-like hierarchical sensitivity across all five providers points to shared advances in model design and training. While multiple factors evolve in tandem, several considerations help narrow the likely contributors.

### *4.2.1. LLM scale*

Of the elements that improve across generations, the first to consider is scale. While parameter counts are often not disclosed, newer models generally tend to have more parameters and to be trained on larger datasets (Kaplan et al., 2020). While greater scale has been shown to benefit tasks requiring access to esoteric cultural references (Loakman et al., 2025), it is less clear that it would matter for our task, where the knowledge required is basic.

A relevant data point comes from our baselines. The sentence-embedding models tested: DistilUSE-Base, MiniLM-L6-v2, MPNet-Base-v2, and MiniLM-L12-v2, range from approximately 22 to 110 million parameters, whereas the earliest LLMs in our sample, such as GPT-3.5, have estimated hundreds of billions of parameters – a difference of roughly three orders of magnitude. Despite this, the transition from embeddings to early LLMs produced little or no improvement in comedian alignment: the best-performing embedding (MPNet-Base-v2) achieved $\rho \approx 0.77$ with comedians, while early LLMs clustered around $\rho \approx 0.76$. In other words, increasing parameter count by roughly three orders of magnitude left comedian alignment essentially flat, suggesting that above the scale of sentence-embedding models, further gains from scale alone are subject to sharply diminishing returns on this task.

The same comparison is informative in a second respect. The embeddings' competence is asymmetric: they approach the best models in our sample against controls ($\rho$ up to 0.94) while remaining weak and inconsistent against comedians (0.43–0.77). What distinguishes the comedian profile is chiefly the prioritisation of LM over SI – sensitivity to the inferential machinery of the joke rather than to what it is about, and this is precisely what general-purpose semantic similarity does not recover. Attention-based representation alone therefore appears sufficient for human-typical but not for expert similarity judgement, which in our sample emerges only in the newer models with reasoning-oriented post-training.

Consistent with this, two of the five providers were represented by their most lightweight model series, Gemini Flash and Anthropic Haiku, which are explicitly optimised for efficiency rather than maximal scale. Within the Qwen series, parameter count did increase across generations, from an undisclosed size in qwen-turbo, to 72 billion in Qwen2.5, to 235 billion in Qwen3, but two features of this increase temper its interpretation. First, training data size remained approximately stable between Qwen2.5 and Qwen3 at around 25 trillion tokens (Yang et al., 2025), arguing against a straightforward data-scaling account. Second, Qwen3 employs a Mixture of Experts (MoE) architecture (Shazeer et al., 2017), in which only a subset of parameters are activated for any given input: approximately 22 billion of the 235 billion total (Yang et al., 2025), meaning the effective computational cost per inference step is comparable to a smaller model[3]. Of all the providers we tested, while most keep their exact parameter counts proprietary, it is likely that only the OpenAI models and xAI experienced a meaningful increase in effective scale between generations, whereas the Gemini Flash and Claude Haiku representatives prioritised efficiency optimisations with stable or modestly growing effective compute.

[2] Gemini 2.5 rated SI variants at ceiling alongside LA, NS and TA, whereas controls penalise SI more heavily than any other mid-hierarchy resource; this is therefore maximally costly against controls and comparatively cheap against comedians, who prioritise LM over SI. Gemini 3 lowers SI, and control alignment recovers from $\rho = 0.44$ to 0.76.

Taken together, these observations suggest that scale alone is unlikely to account for the generational improvement in comedian alignment, and that other aspects of model development likely account for the generational improvement effect.

### *4.2.2. LLM reasoning ability*

A more compelling candidate is the widespread integration of explicit reasoning enhancement techniques: chain-of-thought (CoT) prompting/fine-tuning and outcome-supervised reinforcement learning for reasoning (reasoning RL; Wei et al., 2022) applied across providers. Models achieving the highest comedian alignment uniformly incorporate post-training stages designed to strengthen multi-step inference, including: Qwen3 with reasoning RL (Yang et al., 2025); GPT-5 employing reasoning RL and native CoT (Singh et al., 2026); Grok-4 (xAI, 2025); and Anthropic's Haiku where progression reflects advances in post-training for extended on-demand CoT despite reduced scale (Anthropic, 2024).

This interpretation aligns with Narad et al. (2025), who experimentally demonstrated, via fine-tuning base models on STEM reasoning tasks, that such training causally boosts humour-explanation performance, suggesting transfer from domain-general logical inference to incongruity-resolution processing (captured by Logical Mechanism and Script Opposition in the GTVH – or, if we remain agnostic about humour theory, reasoning trained models seem to capture more of whatever the essence of humour is). The resulting sharper sensitivity to Logical Mechanism and Script Opposition, precisely the knowledge resources most diagnostic of expert comedians, likely reflects an enhanced ability to model the core essence that makes a joke work and distinguishes it as unique. Indeed, expert comedians often regard preserving this essence while altering lesser knowledge resources as joke plagiarism (Cain et al., 2024). Although the evidence here remains correlational (but in line with Narad et al.'s controlled manipulation), reasoning-focused post-training provides the most parsimonious and cross-provider-consistent explanation for why newer models increasingly recover the hierarchical structure that characterises expert human humour understanding.

## 4.3. Implications for the GTVH

Cain et al. (2024) constitutes, to our knowledge, the closest thing to a direct replication of Ruch et al. (1993): using the same stimuli and an equivalent procedure three decades later, a contemporary sample reproduced the predicted similarity profile, with an even stronger linear trend (93.4% vs. 83.7% of variance explained). The closer adherence to the predicted hierarchy in Cain et al. (2024) – in which the SI–LM reversal observed by Ruch et al. was absent on average – likely reflects comedic skill or experience rather than other differences between the two populations, such as cohort or era: consistent with an expertise effect, conformity to the hierarchy within Cain et al.'s own sample was stronger among comedians for whom comedy was their main source of income (though this contrast was only marginally significant). That effect aside, the robustness of this profile across three decades, across populations as different as 1990s undergraduates and working comedians, and despite the dated stimuli, is an underappreciated empirical asset of this paradigm, and one our study builds on by treating the two profiles as stable reference benchmarks.

[3] Note however that performance reached ceiling for the Qwen mid-tier model, so whatever differences between Qwen2.5 and Qwen3 did not affect the models’ performance and thus did not contribute to the generation effect.

Our results add a further, independent form of convergent evidence. The KR-sensitivity profile is not only reproducible across human samples; it is spontaneously recovered by artificial judges without apparent access to the original stimuli: when prompted directly to recall the jokes from Ruch et al.'s (1993) study, the models showed no evidence of familiarity with them (and, although the models proved familiar with the GTVH itself, the task prompt contained no reference to the theory). That frontier models converge specifically on the comedians' steeper, GTVH hierarchy-respecting profile suggests the KR hierarchy captures a real structural regularity of jokes, discoverable from language data alone. As noted in the introduction, we treat such spontaneous alignment as weak to moderate evidence for the theory, with human judgements remaining the gold standard for such tests.

## 4.4. Future directions

The field of large language models is advancing rapidly, and newer models will almost certainly become available by the time this paper is published. Nevertheless, the present study captures a potentially revealing transitional period: further increases in scale appear to have yielded diminishing returns for structural humour sensitivity in the joke-similarity task, whereas the integration of explicit reasoning techniques (chain-of-thought prompting/fine-tuning and reinforcement learning for reasoning) seems to have driven performance toward a practical ceiling on the current stimuli.

Several promising directions for follow-up research include:

- Expanding the stimulus set beyond the classical joke families originally developed by Ruch et al. (1993) and reused in Cain et al. (2024). The present study rests on a deliberately small corpus: three classical joke families, comprising 21 jokes and 18 anchor–variant pairs, inherited from Ruch et al. (1993) and reused in Cain et al. (2024) to preserve comparability with the human benchmarks. Including a wider variety of joke types would test the generalizability of the observed alignment with expert comedians and help identify potential boundary conditions or failure modes.
- Complementing controlled GTVH-based manipulations with ecologically valid materials. For example, crowdsourcing or surveying professional comedians about real-world cases in which they judged another comedian’s material as plagiarised (or too closely derivative) could yield naturally occurring similarity gradients. These could then be used to validate or extend the current paradigm.
- Exploring reinforcement-learning-from-AI-feedback (RLAIF) pipelines in which frontier LLMs serve as similarity/plagiarism detectors to guide joke-generation training. If models reliably reproduce comedians’ fine-grained structural sensitivity, they could provide dense, automatic feedback signals that penalise near-duplicate or training-data-derived outputs and reward greater originality – potentially addressing one of the most persistent limitations in current LLM humour generation.